\documentclass{article}
\usepackage{iclr2027_conference,times}

\usepackage{amsmath,amsfonts,bm}

\def\eqref#1{equation~\ref{#1}}

\def\1{\bm{1}}

\DeclareMathAlphabet{\mathsfit}{\encodingdefault}{\sfdefault}{m}{sl}
\SetMathAlphabet{\mathsfit}{bold}{\encodingdefault}{\sfdefault}{bx}{n}

\usepackage{hyperref}
\usepackage{url}
\usepackage{tcolorbox}
\usepackage{graphicx}

\usepackage{booktabs}
\usepackage{colortbl}
\newcommand{\rev}[1]{\textcolor{black}{#1}}
\definecolor{ablationpurple}{HTML}{E5E5FF}
\usepackage{multirow}
\usepackage{float}
\tcbuselibrary{breakable,listings}

\newtcblisting{promptbox}[1]{
  listing only,
  breakable,
  title={#1},
  colback=gray!3,
  colframe=black!65,
  colbacktitle=black!7,
  coltitle=black,
  fonttitle=\bfseries,
  boxrule=0.5pt,
  arc=1mm,
  boxsep=0.6mm,
  left=1.2mm,
  right=1.2mm,
  top=0.6mm,
  bottom=0.6mm,
  listing options={
    basicstyle=\ttfamily\scriptsize\raggedright,
    breaklines=true,
    columns=fullflexible,
    keepspaces=true,
    showstringspaces=false
  }
}

\title{Unlocking What MLLMs Already See for Hallucination Mitigation}

\author{Yifeng Yang$^{1}$\thanks{Equal contribution; order decided by a coin flip. $^{\dagger}$Corresponding author: \href{mailto:ynylincoln@sjtu.edu.cn}{ynylincoln@sjtu.edu.cn}.}\,, Jubo Feng$^{1*}$, Zhaoyu Zeng$^{1,3}$, Xinbing Wang$^{1}$, Nanyang Ye$^{1,2,3\dagger}$ \\
$^1$ Shanghai Jiao Tong University, Shanghai, China\\
$^2$ Shanghai Artificial Intelligence Laboratory, Shanghai, China\\
$^3$ Shanghai Innovation Institute, Shanghai, China
}

\iclrfinalcopy
\begin{document}

\maketitle

\begin{abstract}
Hallucinations remain a critical challenge for Multimodal Large Language Models (MLLMs), which often generate statements inconsistent with the input image. In this work, we uncover a \textbf{generation-verification gap}: although an MLLM may hallucinate during generation, it can often recognize these hallucinations when its output is decomposed into atomic claims and each claim is independently verified against the image. Building on this observation, we propose a self-supervised framework called \textbf{SVG-OPD} (\emph{\textbf{S}elf-\textbf{V}erification \textbf{G}uided \textbf{O}n-\textbf{P}olicy \textbf{D}istillation}), which turns this self-verification capability into more reliable generation behavior. SVG-OPD first elicits complementary fact-oriented and probing responses, decomposes them into atomic claims, and self-verifies each claim to identify hallucinated and non-hallucinated content. These verified claims are then provided as privileged information to a frozen teacher, whose token-level distributions supervise student-generated trajectories through on-policy distillation. Unlike existing training methods, SVG-OPD requires neither external knowledge nor a stronger teacher model, instead exploiting the MLLM's own visual verification capability for hallucination-aware post-training. Extensive experiments across generative and discriminative hallucination benchmarks, model families, and scales show that SVG-OPD substantially mitigates hallucinations while broadly preserving general multimodal capabilities. Our code is available at \url{https://github.com/fengjubo/svg-opd}.
\end{abstract}

\section{Introduction} \label{sec:intro}
Multimodal Large Language Models (MLLMs) have achieved impressive progress in visual understanding, open-ended question answering, and multimodal reasoning \citep{achiam2023gpt,liu2023visual,bai2025qwen3,liuanchor}. Nevertheless, even state-of-the-art MLLMs frequently generate statements that are inconsistent with the visual content, a phenomenon commonly referred to as visual hallucination \citep{li2023evaluating,wang2024amberllmfreemultidimensionalbenchmark}. Such hallucinations undermine the reliability of model outputs and hinder their deployment in real-world settings \citep{liu2024survey}.

Existing learning-based hallucination mitigation methods typically mitigate hallucination by introducing a stronger source of supervision, including external teacher models \citep{li2024vlfeedback}, preference annotations \citep{yu2024rlhf}, or additional visual feedback \citep{chen2026decoupling}. Despite their effectiveness, these approaches largely share an implicit assumption: correcting hallucinations requires external supervision that is better than what the model itself can provide. This raises a less explored question:
\begin{tcolorbox}[colback=gray!10,%
    colframe=black,%
    width=\linewidth,%
    arc=1mm, auto outer arc,
    boxrule=0.5pt,
   ]
\emph{\textbf{Can the MLLM identify its own hallucinations without acquiring external knowledge?}}
\end{tcolorbox}

\begin{figure}[t]
    \centering
    \includegraphics[width=\linewidth]{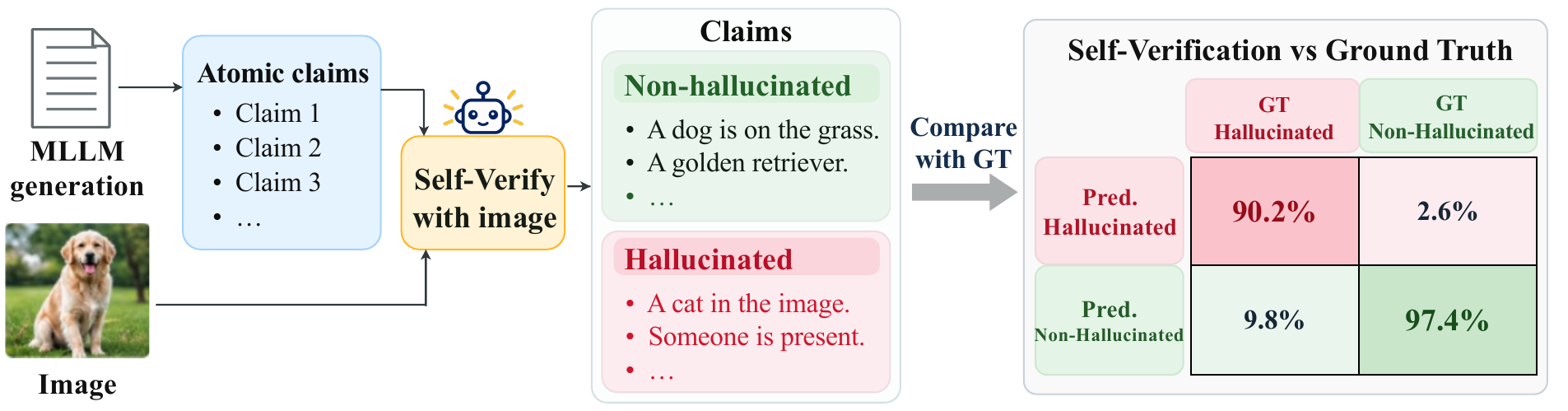}
    \caption{
    \textbf{MLLMs exhibit a generation-verification gap.} Although hallucinations may arise during MLLM  generation, the MLLM can often identify them through atomic claim verification against the image. We evaluate this self-verification capability using Qwen3-VL-8B-Instruct on 622 atomic claims from 150 randomly sampled AMBER-Gen examples~\citep{wang2024amberllmfreemultidimensionalbenchmark}. Self-verification correctly detects 90.2\% of hallucinated claims and correctly accepts 97.4\% of non-hallucinated claims. Ground-truth labels are derived from the original AMBER-Gen annotations when applicable and manually annotated otherwise.
    }
    \label{fig:intro_teaser}
\end{figure}

Inspired by the aforementioned works, we conduct
an empirical analysis and find that MLLMs can often accurately identify hallucinations in their own outputs.
As shown in Figure~\ref{fig:intro_teaser}, we first let the MLLM generate a response, then decompose it into atomic visual claims and ask the same MLLM to check each claim against the image. Despite producing hallucinations during generation, the MLLM achieves high verification accuracy on both hallucinated and non-hallucinated claims. Thus, the MLLM can often recognize hallucinations in its own output even when it fails to avoid them during generation. We refer to this discrepancy as the generation-verification gap. This gap suggests a different view of visual hallucination: hallucination does not always mean that the model lacks the relevant visual knowledge; instead, the model may already know the correct answer but fail to reliably express it during generation.

Motivated by this generation-verification gap, we propose \textbf{SVG-OPD}, a self-supervised post-training framework for MLLMs that extracts the model's latent visual judgments and internalizes them into its generation policy through two components.
\textbf{(1) Atomic visual self-verification:} To address the difficulty of verifying complex open-ended responses, we introduce an atomic self-verification procedure in Section \ref{sec:evidence_construction}. We decompose sampled responses into independent atomic visual propositions and let the MLLM re-examine the image to distinguish non-hallucinated claims from hallucinated ones. This converts response-level factual assessment into localized verification decisions, allowing the model's existing visual knowledge to be extracted more reliably.
\textbf{(2) Self-verification guided on-policy distillation:} To incorporate the above self-verified atomic evidence into the model's generation policy, we introduce an evidence-aware teacher and perform on-policy distillation in Section \ref{sec:svg_opd}. The teacher is built from the MLLM itself but additionally conditions on the above self-verified atomic evidence. It then supervises responses sampled from the student's current policy through on-policy distillation \citep{agarwal2024policy}, keeping supervision aligned with the student's evolving generation distribution. By internalizing the post-generation verification evidence, SVG-OPD enables the model to move from recognizing hallucinations after generation to reducing them during generation.

\textbf{Contributions.} We explore a self-supervised approach to hallucination mitigation: improving generation by exploiting the model's own verification capability. We identify a generation-verification gap: MLLMs can often recognize hallucinations in their own responses when visual claims are isolated and explicitly verified against the image. Building on this finding, we propose SVG-OPD, a self-supervised framework that extracts self-verified atomic visual evidence and internalizes the resulting guidance through on-policy distillation, without external supervision or evidence at inference time. Extensive experiments across multiple benchmarks, including 7 main evaluation criteria and diverse backbone architectures, demonstrate substantial reductions in hallucination while maintaining strong general multimodal capabilities.

\section{Related Work}
\textbf{Internal Model Signals for Hallucination Mitigation.} Hallucinations in MLLMs often arise from an imbalance between visual evidence and language priors \citep{favero2024multi,liu2024paying}. Recent approaches therefore seek to recover or amplify visually grounded signals already present in the model. VCD \citep{leng2023mitigatingobjecthallucinationslarge} contrasts predictions under clean and distorted visual inputs to reduce reliance on language priors, while ICD \citep{wang2024mitigatinghallucinationslargevisionlanguage} constructs contrastive distributions through perturbed instructions. DeCo \citep{wang2025mllmseedynamiccorrection} further shows that visually grounded predictions can emerge in intermediate layers even when the final output hallucinates, and leverages these intermediate signals to guide decoding. \rev{TACO \citep{liu2026taming} refines responses at inference time through self-verification.} These methods reveal that useful hallucination-related signals are already encoded within the model, but primarily exploit them through inference-time interventions, introducing additional computational overhead during generation. In contrast, our approach turns the model's own visual judgments into a training-time objective, internalizing these signals directly into the generation policy and incurring no additional inference-time overhead.

\textbf{Training-Time Hallucination Mitigation.} Hallucination in MLLMs has also been actively addressed through training-time interventions that improve visual grounding by refining supervision signals \citep{yu2025rlaif} or optimization objectives \citep{wang2024mdpo}. A prominent line of work constructs training signals that explicitly distinguish grounded from hallucinated content. HA-DPO \citep{zhao2024hallucinationsenhancinglvlmshallucinationaware} aligns models with preferred non-hallucinated responses through preference optimization, while HALVA \citep{sarkar2025mitigatingobjecthallucinationmllms} uses fine-grained contrastive supervision between grounded and hallucinated content. RLSF-V \citep{herlsf} instead derives self-feedback from uncertainty in the model's generation distribution \rev{to construct response-level preference pairs for DPO \citep{rafailov2023direct}}. These approaches demonstrate the effectiveness of training-time alignment, but rely on preference pairs, constructed contrastive supervision, or uncertainty-based feedback. \rev{Our method instead directly elicits the model's own visual signals via two complementary views and distills the signals into the generation policy through token-level supervision on student-generated trajectories}.
\section{Method}
\label{sec:method}

\begin{figure}[ht]
    \centering
    \includegraphics[width=\linewidth]{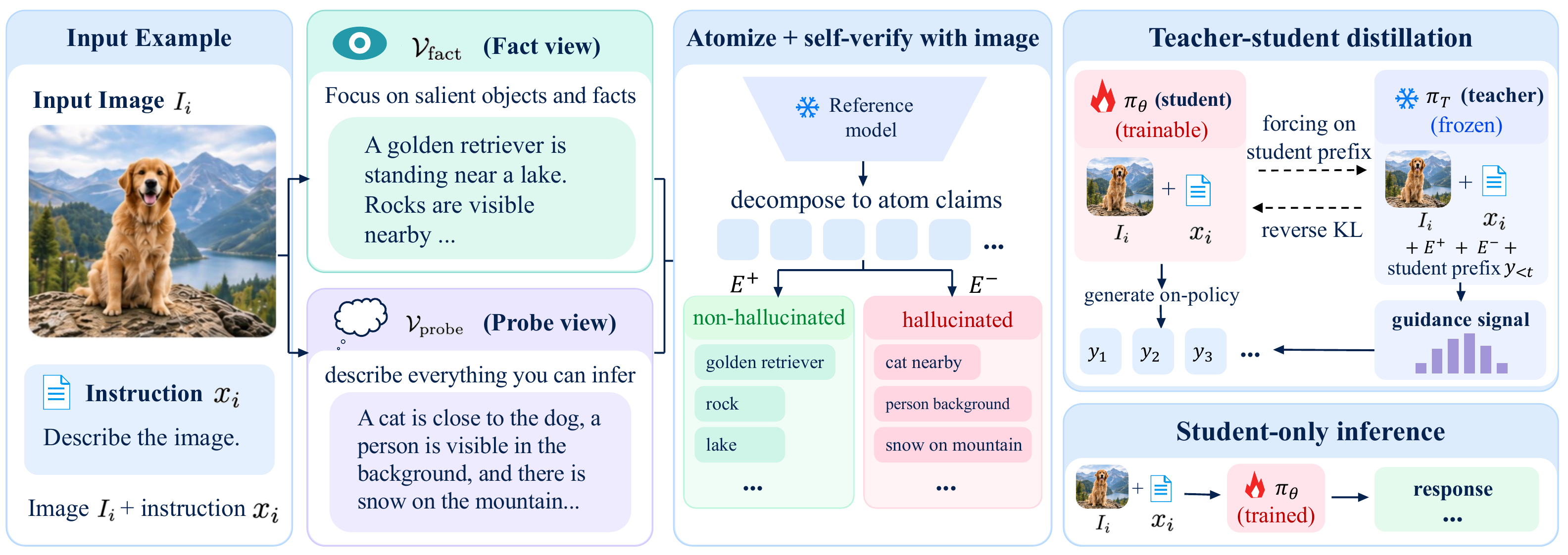}
    \vspace{-4mm}
    \caption{Overview of SVG-OPD. The reference model generates responses under fact-oriented and probing views, decomposes them into atomic visual claims, and verifies each claim against the image to construct non-hallucinated claims $E_i^+$ and hallucinated claims $E_i^-$. The frozen teacher conditions on this evidence to provide next-token distributions along student-generated trajectories. The student $\pi_\theta$ learns from these distributions through on-policy reverse-KL distillation and uses only the image input and instruction at inference time.}
    \label{fig:method_overview}
\end{figure}

We introduce a self-supervised teacher-student framework that turns visual judgments elicited after generation into guidance for generation. We first formulate the task and learning objective (Section~\ref{sec:problem_formulation}). We then elicit responses under two complementary views, decompose them into atomic visual claims, and verify these claims against the image to construct non-hallucinated and hallucinated claims (Section~\ref{sec:evidence_construction}). These self-verified claims serve as privileged information for a frozen teacher, which provides token-level guidance along the student's own trajectories (Section~\ref{sec:svg_opd}). We distill this guidance into the student through an on-policy objective (Eq.~\ref{eq:svg_opd_objective}), enabling generation from the image and instruction alone at inference time. Figure~\ref{fig:method_overview} illustrates the overall framework. We next describe each component in detail.

\subsection{Problem Formulation}
\label{sec:problem_formulation}

Given an image-instruction pair $(I_i,x_i)$, an MLLM with policy $\pi_\theta$ generates a response $y_i=(y_{i,1},\ldots,y_{i,T_i})$ of length $T_i=|y_i|$ autoregressively:
\begin{equation}
y_{i,t}\sim\pi_\theta(\cdot\mid I_i,x_i,y_{i,<t}),
\qquad t=1,\ldots,T_i,
\label{eq:student_rollout}
\end{equation}
where $y_{i,<t}=(y_{i,1},\ldots,y_{i,t-1})$ denotes the previously generated tokens. Visual hallucination occurs when the response contains claims that are not supported by the image. Our objective is to learn a generation policy that reduces visual hallucinations while preserving relevant, visually grounded content, using supervision derived from the model's own visual judgments rather than human corrections or an external teacher. The learned policy must generate directly from the original image and instruction, without requiring atomic evidence or a teacher at inference time.

\subsection{Eliciting and Verifying Atomic Claims}
\label{sec:evidence_construction}
\begin{figure}[!h]
    \centering
    \includegraphics[width=\linewidth]{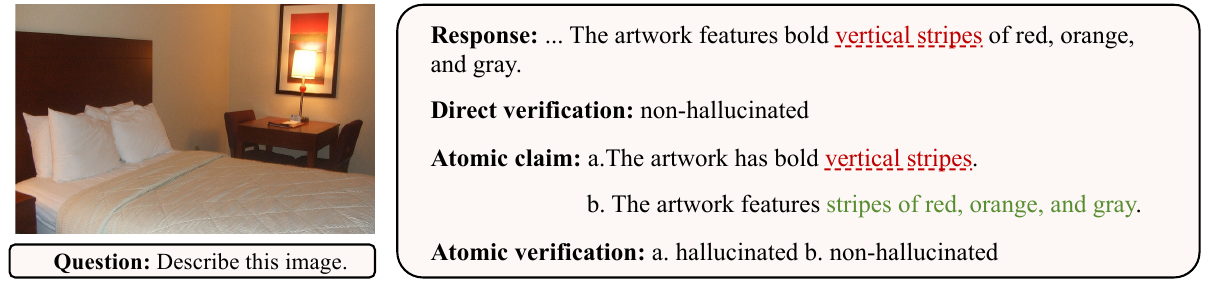}
    \vspace{-0.3cm}
    \caption{An example of atomic claim verification. Direct verification labels the response as non-hallucinated, overlooking the incorrect description of stripe orientation. Decomposing the response into atomic claims allows the hallucinated orientation claim and the non-hallucinated color claim to be correctly verified separately.}
    \label{fig:atomic}
\end{figure}

Motivated by the generation-verification gap discussed in Section~\ref{sec:intro}, we first elicit hallucinated and non-hallucinated claims through two complementary problem views: a \emph{probing view} $\mathcal V_{\mathrm{probe}}$ and a \emph{fact-oriented view} $\mathcal V_{\mathrm{fact}}$. Specifically, $\mathcal V_{\mathrm{probe}}$ encourages the MLLM to explore the image as broadly as possible, thereby increasing the chance of hallucinated claims as longer responses shift the model's attention away from image tokens and toward language priors. In contrast, $\mathcal V_{\mathrm{fact}}$ instructs the model to report only salient objects and facts that are clearly supported by the image. (The full instructions are provided in Appendix.) Based on these two complementary views $\mathcal V_{\mathrm{fact}}$ and $\mathcal V_{\mathrm{probe}}$, we use the original MLLM before post-training \textcolor{black}{$\pi_T$} to generate responses for each image $I_i$:
\begin{equation}
y_{i,t}^{\mathrm{fact}}\sim \textcolor{black}{\pi_T}(\cdot\mid I_i,x_i,\mathcal V_{\mathrm{fact}},y_{i,<t}^{\mathrm{fact}}),
\quad
y_{i,t}^{\mathrm{probe}}\sim \textcolor{black}{\pi_T}(\cdot\mid I_i,x_i,\mathcal V_{\mathrm{probe}},y_{i,<t}^{\mathrm{probe}}).
\label{eq:generation_views}
\end{equation}
\paragraph{From responses to atomic claims.}
The above two views shape the responses generated by the model, but do not yet indicate which parts should provide supervision. As shown in Figure \ref{fig:atomic}, a response may contain both hallucinated and non-hallucinated visual propositions: a single sentence may describe one visual fact correctly while hallucinating an object, attribute, or relation. Because language models struggle to attend to relevant details in long contexts \citep{liu2024lost}, and a single response can contain both non-hallucinated and hallucinated content, response-level verification may overlook localized hallucinations \citep{min2023factscore}.\footnote{See Appendix~\ref{app:atomic_decomposition} for a comparison of atomic-level and response-level verification.}
We therefore decompose each response into atomic visual claims, allowing each claim to be verified independently against the image.

Specifically, we use
$\operatorname{Atomize}_{\textcolor{black}{\pi_T}}(\cdot)$ to represent the
claim-level decomposition performed by the reference model \textcolor{black}{$\pi_T$}:
\begin{equation}
\begin{aligned}
\mathcal A_i^{\mathrm{fact}}=\operatorname{Atomize}_{\textcolor{black}{\pi_{T}}}
\left(y_i^{\mathrm{fact}}\right)
=
\{a_{i,j}^{\mathrm{fact}}\},\quad
\mathcal A_i^{\mathrm{probe} }= \operatorname{Atomize}_{\textcolor{black}{\pi_T}}
\left(y_i^{\mathrm{probe}}\right)
=
\{a_{i,j}^{\mathrm{probe}}\}.
\end{aligned}
\label{eq:atomic_decomposition}
\end{equation}
where $a_{i,j}^{\mathrm{fact}}$ and $a_{i,j}^{\mathrm{probe}}$ are the
$j$-th atomic visual claims extracted from the corresponding responses,
each serving as an independent unit for subsequent verification against the corresponding image $I_i$.

\paragraph{From atomic claims to self-verification.}
We next reuse the reference model \textcolor{black}{$\pi_T$} as an atomic verifier to assess each claim against the image. Specifically,
$\operatorname{Verify}_{\textcolor{black}{\pi_T}}(I_i,a)$ re-examines the image $I_i$ and individually judges the visual validity of an atomic claim:
\begin{equation}
s_i(a)
=
\operatorname{Verify}_{\textcolor{black}{\pi_T}}(I_i,a),
a\in
\mathcal A_i^{\mathrm{fact}}
\cup
\mathcal A_i^{\mathrm{probe}},
\label{eq:self_verification}
\end{equation}
where $s_i(a)$ labels the claim as \emph{non-hallucinated}, \emph{hallucinated}, or \emph{uncertain}, as judged by \textcolor{black}{$\pi_T$} (see the verifier prompt in Appendix). This verification step turns the two generation views into complementary evidence sources:
\begin{equation}
\begin{aligned}
E_i^+
&=
\{a\in\mathcal \{a_{i,j}^{\mathrm{fact}}\}
\mid s_i(a)=\text{non-hallucinated}\},\\
E_i^-
&=
\{a\in\mathcal \{a_{i,j}^{\mathrm{probe}}\}
\mid s_i(a)=\text{hallucinated}\}.
\end{aligned}
\label{eq:signed_evidence}
\end{equation}
The \emph{fact-oriented view} provides verified visual facts, while the \emph{probing view} provides claims that the model generated but the verifier subsequently identifies as hallucinated; uncertain claims are discarded. We intentionally construct $E_i^+$ from the fact-oriented view and $E_i^-$ from the probing view, as the two views are designed to preferentially elicit image-consistent and hallucination-prone claims, respectively.

\subsection{Self-Verification Guided On-Policy Distillation}
\label{sec:svg_opd}
Self-verification shows that an MLLM can reliably distinguish hallucinated from
non-hallucinated visual claims produced by its own generation policy. To bridge this
generation--verification gap, we introduce \emph{\textbf{S}elf-\textbf{V}erification \textbf{G}uided \textbf{O}n-\textbf{P}olicy
\textbf{D}istillation} (\textbf{SVG-OPD}), which transfers post-generation verification signals back into
the generation policy. SVG-OPD uses self-verified atomic evidence as privileged information to construct a
frozen teacher that supervises the student's own trajectories, while the student itself
observes only the input image and instruction $(I_i, x_i)$.

\paragraph{Sampling from the evolving student policy.}
At each training iteration, we sample trajectories from the current student policy
$\pi_\theta$:
\begin{equation}
y_{i,t} \sim \pi_\theta(\cdot \mid I_i, x_i, y_{i,<t}),
\end{equation}
where $\pi_\theta$ denotes the student policy being continuously updated during
training. The student itself never
observes the self-verified atomic evidence $(E_i^+,E_i^-)$ and conditions only on
the input image and instruction $(I_i,x_i)$, matching the information available at
inference time.

\paragraph{Evidence-aware teacher guidance.}
We reuse the original MLLM before post-training as the teacher $\pi_T$, and provide it with the self-verified atomic evidence. Under teacher
forcing on each prefix of the student-generated trajectory, the teacher produces the
next-token score distribution:
\begin{equation}
\pi_T\!\left(
\cdot\mid I_i,\,
x_i,E_i^+,E_i^-,\,
y_{i,<t}
\right),
\label{eq:teacher_distribution}
\end{equation}
where $\pi_T$ remains frozen throughout training, and $E_i^+$ and $E_i^-$ are the
verified non-hallucinated and hallucinated claims obtained in the previous section,
respectively. Notably, the teacher receives no external knowledge and simply converts the model's own self-verification into token-level generation guidance at each student-generated prefix by conditioning on the self-verified atomic evidence.

\paragraph{On-Policy Distillation.}
To internalize the teacher's verification guidance into the student policy, we follow
prior work on on-policy distillation~\citep{agarwal2024policy,gu2024minillm} and
minimize the reverse KL divergence from the student to the evidence-conditioned teacher along student-generated trajectories. For each sampled response $y_i$, we optimize
\begin{equation}
    \begin{aligned}
     D_{\mathrm{KL}}(y_i;\theta)
    ={}&\frac{1}{T_i}\sum_{t=1}^{T_i}
    D_{\mathrm{KL}}\Bigl(
    \pi_\theta(\cdot\mid I_i,x_i,y_{i,<t})
    \Vert\;
    \pi_T\!\left(
    \cdot\mid I_i,x_i,E_i^+,E_i^-,y_{i,<t}
    \right)
    \Bigr).
    \end{aligned}
    \label{eq:token_rkl}
    \end{equation}
    Finally, the overall SVG-OPD objective minimizes the expected divergence under the
    student's on-policy trajectory distribution:
    \begin{equation}
    \mathcal L_{\mathrm{SVG\text{-}OPD}}(\theta)
    =
    \mathbb E_{(I_i,x_i,E_i)\sim\mathcal D_E}
    \left[
    \mathbb E_{y_i\sim\pi_\theta(\cdot\mid I_i,x_i)}
    \left[
     D_{\mathrm{KL}}(y_i;\theta)
    \right]
    \right].
    \label{eq:svg_opd_objective}
    \end{equation}
    where \(E_i = (E_i^{+}, E_i^{-})\) and \(\mathcal{D}_E\) denotes the training set of image-instruction pairs augmented with their self-verified atomic evidence. Only the student policy $\pi_\theta$ is updated during optimization, whereas the teacher $\pi_T$
is frozen throughout training and provides privileged supervision conditioned on
the self-verified evidence. Importantly, both teacher and student policies operate on the same student-generated prefix $y_{i,<t}$. This keeps the teacher supervision aligned with states visited by the evolving student, which is intended to alleviate potential distribution mismatch between training and inference \citep{ross2011reduction}. \footnote{See Appendix~\ref{app:off_policy_distillation} for an empirical comparison of on-policy and off-policy distillation.}

Taken together, SVG-OPD provides a closed loop from self-verification to
generation: atomic evidence exposes visual judgments that the MLLM can verify,
the privileged teacher converts these judgments into trajectory-level
supervision, and on-policy distillation internalizes this supervision into a
student that requires no privileged information at inference time.

\section{Experiments}
\label{sec:experiments}

\subsection{Experimental Setup}
\label{sec:experimental_setup}

\paragraph{Baselines.}
We compare our approach with several representative hallucination mitigation methods, spanning both decoding-time and training-time strategies. The decoding-time baselines include VCD~\citep{leng2023mitigatingobjecthallucinationslarge}, ICD~\citep{wang2024mitigatinghallucinationslargevisionlanguage}, and DeCo~\citep{wang2025mllmseedynamiccorrection}, while the training-time baselines consist of HA-DPO~\citep{zhao2024hallucinationsenhancinglvlmshallucinationaware}, HALVA~\citep{sarkar2025mitigatingobjecthallucinationmllms}, and RLSF-V~\citep{herlsf}. For a fair comparison, all baselines are implemented based on Qwen3-VL-8B, and their hyperparameters follow the settings specified in the corresponding original papers. Beyond the main experiments on Qwen3-VL-8B, we also apply our method to Qwen3-VL-4B-Instruct\rev{,} Qwen2.5-VL-7B-Instruct~\citep{bai2025qwen25vltechnicalreport}\rev{, and LLaVA-OneVision-1.5-8B-Instruct \citep{an2025llava}}, demonstrating its applicability across different model families and scales.

\paragraph{Implementation Details.} For a fair comparison, we follow the experimental setup of RLSF-V~\citep{herlsf} and train on 10K unlabeled image-instruction pairs from the RLAIF-V dataset \citep{yu2025rlaif}. We use the VeRL training framework and train our method with AdamW using a learning rate of $1\times10^{-6}$ and a global batch size of 64. For each training input, the student model performs a single rollout, with both the temperature and top-p set to 1.0. At inference time, all methods use the same prompt for a fair comparison and adopt greedy decoding to eliminate stochasticity introduced by sampling. All experiments are conducted on 8 NVIDIA H100 80GB GPUs.

\paragraph{Benchmarks.}
We evaluate our SVG-OPD from three perspectives: generative hallucination, discriminative hallucination, and general multimodal capability.
\textbf{(1)} For generative hallucination, we use AMBER-Gen~\citep{wang2024amberllmfreemultidimensionalbenchmark} and Object HalBench~\citep{rohrbach2019objecthallucinationimagecaptioning}.
\textbf{(2)} For discriminative hallucination, we use AMBER-Dis~\citep{wang2024amberllmfreemultidimensionalbenchmark}, which evaluates binary visual judgments of object existence, attributes, and relationships.
\textbf{(3)} To assess whether hallucination mitigation preserves general multimodal ability, we further evaluate on MMStar~\citep{chen2024rightwayevaluatinglarge}, which measures multimodal understanding across diverse visual reasoning tasks, as well as RealWorldQA~\citep{realworldqa2024}, MMMU-val~\citep{yue2024mmmumassivemultidisciplinemultimodal}, MME~\citep{fu2025mmecomprehensiveevaluationbenchmark}, MathVista-testmini~\citep{lu2024mathvistaevaluatingmathematicalreasoning}, MMBench-Dev Circular~\citep{liu2024mmbenchmultimodalmodelallaround}, and MM-Vet v2~\citep{yu2024mm}.

\paragraph{Evaluation Metrics.}
On AMBER-Gen, we report CHAIR, HalRate, and Cog, which measure the proportion of hallucinated object mentions, the proportion of responses containing hallucinated objects, and the frequency of mentioning predefined hallucination-prone
objects, respectively.
On Object HalBench, we report response-level (Resp.) and mention-level (Ment.) hallucination rates.
On AMBER-Dis, we report accuracy and F1 score.
For the general multimodal benchmarks, we follow their standard evaluation protocols and report accuracy or benchmark-specific scores as appropriate.
Details of each metric and benchmark are provided in Appendix \ref{sec:metrics}.

\subsection{Main Results}
\label{sec:main_results}

As shown in Table \ref{tab:main_results}, SVG-OPD consistently improves hallucination-related performance across both generative and discriminative settings, while preserving strong general multimodal capability.
\begin{table}[ht]
    \centering
    \caption{Comparison on generative hallucination, discriminative hallucination, and MMStar using the Qwen3-VL-8B-Instruct backbone. }
    \label{tab:main_results}
    \setlength{\tabcolsep}{3.8pt}
    \resizebox{\textwidth}{!}{%
    \begin{tabular}{lccc cc cc c}
    \toprule
    & \multicolumn{3}{c}{AMBER-Gen $\downarrow$}
    & \multicolumn{2}{c}{Object HalBench $\downarrow$}
    & \multicolumn{2}{c}{AMBER-Dis $\uparrow$}
    & MMStar $\uparrow$ \\
    \cmidrule(lr){2-4}\cmidrule(lr){5-6}\cmidrule(lr){7-8}\cmidrule(l){9-9}
    Model & CHAIR & HalRate & Cog & Resp. & Ment. & Acc. & F1 & Acc. \\
    \midrule
    Qwen3-VL-8B-Instruct~\citep{bai2025qwen3} & 7.7 & 61.2 & 3.8 & 18.8 & 8.9 & 87.3 & 90.3 & \underline{62.0} \\
    VCD ~\citep{leng2023mitigatingobjecthallucinationslarge}                   & 9.1 & 65.8 & 4.3 & 21.2 & 10.4 & 86.5 & 89.6 & 55.3 \\
    ICD ~\citep{wang2024mitigatinghallucinationslargevisionlanguage}                   & 8.1 & 65.6 & 4.2 & 19.0 & 9.6 & 87.0 & 90.1 & \underline{62.0} \\
    DeCo ~\citep{wang2025mllmseedynamiccorrection}                  & 7.5 & 60.6 & 3.9 & 17.8 & 8.5 & 87.6 & 90.6 & 55.3 \\
    HA-DPO~\citep{zhao2024hallucinationsenhancinglvlmshallucinationaware}                 & 7.6 & 59.1 & 3.6 & 15.5 & 7.3 & 87.2 & 90.2 & 56.3 \\
    RLSF-V~\citep{herlsf}                 & 6.5 & 47.3 & \underline{2.3} & \underline{13.2} & \underline{6.2} & \underline{88.3} & \underline{91.2} & \underline{62.0} \\
    HALVA ~\citep{sarkar2025mitigatingobjecthallucinationmllms}                 & \underline{6.0} & \textbf{38.8} & 2.8 & 18.8 & 9.0 & 87.2 & 90.4 & 59.6 \\
    \midrule
    \rowcolor{ablationpurple}SVG-OPD (ours)         & \textbf{5.7} & \underline{41.2} & \textbf{1.7} & \textbf{11.6} & \textbf{5.5} & \textbf{88.5} & \textbf{91.3} & \textbf{62.3} \\
    \bottomrule
    \end{tabular}
    }
    \end{table}

\textbf{(1) Hallucination Mitigation on Generative Tasks.} On AMBER-Gen, SVG-OPD achieves the lowest CHAIR and Cog scores of 5.7 and 1.7, substantially improving over the vanilla model's 7.7 and 3.8, respectively. It also reduces HalRate from 61.2 to 41.2. On Object HalBench, SVG-OPD obtains the best response- and mention-level hallucination rates of 11.6 and 5.5, outperforming all competing methods and demonstrating more reliable generation grounded in visual evidence.

\textbf{(2) Generalization to Discriminative Tasks.} On AMBER-Dis, SVG-OPD achieves the best 88.5\% accuracy and 91.3\% F1 score, exceeding both the vanilla model and all hallucination mitigation baselines. These results show that the improved visual grounding learned during generation transfers effectively to discriminative object-existence judgments.

\textbf{(3) Generalization to General Multimodal Tasks.} On MMStar, SVG-OPD reaches 62.3\% accuracy, slightly improving upon the vanilla model's 62.0\% and achieving the best result among all compared methods. This trend further holds across the broader general multimodal evaluation in Table \ref{tab:general_multimodal}, where SVG-OPD consistently preserves general capabilities on more general multimodal benchmarks. These results show that our SVG-OPD mitigates hallucinations without sacrificing broader multimodal capabilities.
\begin{table}[ht]
    \centering
    \caption{General multimodal benchmark performance before and after applying SVG-OPD to Qwen3-VL-8B-Instruct.}
    \label{tab:general_multimodal}
    \small
    \setlength{\tabcolsep}{8pt}
    \begin{tabular}{lccc}
    \toprule
    Benchmark & Vanilla & +SVG-OPD & Change \\
    \midrule
    RealWorldQA ~\citep{realworldqa2024}        & \underline{69.28}   & \textbf{69.41}   & \textcolor{green!50!black}{+0.13} \\
    MMMU-val ~\citep{yue2024mmmumassivemultidisciplinemultimodal}             & \underline{51.89}   & \textbf{52.33}   & \textcolor{green!50!black}{+0.44} \\
    MME ~\citep{fu2025mmecomprehensiveevaluationbenchmark}            & \underline{2401.38} & \textbf{2411.24} & \textcolor{green!50!black}{+9.86} \\
    MathVista-testmini~\citep{lu2024mathvistaevaluatingmathematicalreasoning}     & \underline{44.70}   & \textbf{46.10}   & \textcolor{green!50!black}{+1.40} \\
    MMBench ~\citep{liu2024mmbenchmultimodalmodelallaround}   & \underline{84.98}   & \textbf{85.14}   & \textcolor{green!50!black}{+0.16} \\
    MM-Vet v2~\citep{yu2024mm}      & \underline{67.49}   & \textbf{68.84}   & \textcolor{green!50!black}{+1.35} \\
    \bottomrule
    \end{tabular}
    \end{table}

\subsection{Ablation Analysis}
\label{sec:ablations}

\paragraph{Cross-backbone generalization.}
To examine whether the benefits of SVG-OPD extend beyond a specific backbone,
we further evaluate it across different MLLM families and scales.
Table~\ref{tab:cross_backbone} shows that SVG-OPD generalizes consistently across
different MLLM backbones and scales. Across all \rev{four} backbones, SVG-OPD improves
every hallucination metric on AMBER-Gen and Object HalBench, while also improving
AMBER-Dis and maintaining MMStar performance. \rev{The improvements on LLaVA-OneVision-1.5-8B-Instruct and Qwen series further support that the
effectiveness of SVG-OPD is not tied to a particular model family or scale.}

\begin{table}[ht]
\centering
\caption{Cross-backbone results. For each backbone, we compare the corresponding vanilla model with the model trained using SVG-OPD.}
\label{tab:cross_backbone}
\setlength{\tabcolsep}{3.2pt}
\resizebox{\textwidth}{!}{%
\begin{tabular}{llccc cc cc c}
\toprule
& & \multicolumn{3}{c}{AMBER-Gen $\downarrow$}
& \multicolumn{2}{c}{Object HalBench $\downarrow$}
& \multicolumn{2}{c}{AMBER-Dis $\uparrow$}
& MMStar $\uparrow$ \\
\cmidrule(lr){3-5}\cmidrule(lr){6-7}\cmidrule(lr){8-9}\cmidrule(l){10-10}
Backbone & Model & CHAIR & HalRate & Cog & Resp. & Ment. & Acc. & F1 & Acc. \\
\midrule
\multirow{2}{*}{\rev{\shortstack[l]{LLaVA-OneVision-1.5-\\8B-Instruct \citep{an2025llava}}}}
& \rev{Vanilla} & \rev{7.5} & \rev{62.4} & \rev{6.6} & \rev{21.3} & \rev{11.0} & \rev{83.5} & \rev{88.3} & \rev{66.0} \\
& \cellcolor{ablationpurple}\rev{SVG-OPD} & \cellcolor{ablationpurple}\rev{\textbf{5.8}} & \cellcolor{ablationpurple}\rev{\textbf{36.8}} & \cellcolor{ablationpurple}\rev{\textbf{4.1}} & \cellcolor{ablationpurple}\rev{\textbf{8.9}} & \cellcolor{ablationpurple}\rev{\textbf{4.2}} & \cellcolor{ablationpurple}\rev{\textbf{86.7}} & \cellcolor{ablationpurple}\rev{\textbf{90.4}} & \cellcolor{ablationpurple}\rev{\textbf{66.6}} \\
\midrule
\multirow{2}{*}{Qwen3-VL-4B-Instruct~\citep{bai2025qwen3}}
& Vanilla    & \underline{8.0} & \underline{61.6} & \underline{3.7} & \underline{21.3} & \underline{10.2} & \underline{89.8} & \underline{92.2} & \underline{59.5} \\
& \cellcolor{ablationpurple}SVG-OPD & \cellcolor{ablationpurple}\textbf{5.9} & \cellcolor{ablationpurple}\textbf{41.3} & \cellcolor{ablationpurple}\textbf{1.9} & \cellcolor{ablationpurple}\textbf{14.8} & \cellcolor{ablationpurple}\textbf{7.2} & \cellcolor{ablationpurple}\textbf{90.1} & \cellcolor{ablationpurple}\textbf{92.6} & \cellcolor{ablationpurple}\textbf{59.6} \\
\midrule
\multirow{2}{*}{Qwen2.5-VL-7B-Instruct~\citep{bai2025qwen25vltechnicalreport}}
& Vanilla    & \underline{5.0} & \underline{26.2} & \underline{1.8} & \underline{11.3} & \underline{6.0} & \underline{86.5} & \underline{90.3} & \underline{60.9} \\
& \cellcolor{ablationpurple}SVG-OPD & \cellcolor{ablationpurple}\textbf{4.3} & \cellcolor{ablationpurple}\textbf{23.2} & \cellcolor{ablationpurple}\textbf{1.5} & \cellcolor{ablationpurple}\textbf{8.7} & \cellcolor{ablationpurple}\textbf{4.5} & \cellcolor{ablationpurple}\textbf{87.7} & \cellcolor{ablationpurple}\textbf{91.2} & \cellcolor{ablationpurple}\textbf{61.3} \\
\midrule
\multirow{2}{*}{Qwen3-VL-8B-Instruct~\citep{bai2025qwen3}}
& Vanilla    & \underline{7.7} & \underline{61.2} & \underline{3.8} & \underline{18.8} & \underline{8.9} & \underline{87.3} & \underline{90.3} & \underline{62.0} \\
& \cellcolor{ablationpurple}SVG-OPD & \cellcolor{ablationpurple}\textbf{5.7} & \cellcolor{ablationpurple}\textbf{41.2} & \cellcolor{ablationpurple}\textbf{1.7} & \cellcolor{ablationpurple}\textbf{11.6} & \cellcolor{ablationpurple}\textbf{5.5} & \cellcolor{ablationpurple}\textbf{88.5} & \cellcolor{ablationpurple}\textbf{91.3} & \cellcolor{ablationpurple}\textbf{62.3} \\
\bottomrule
\end{tabular}
}
\end{table}

\paragraph{Non-hallucinated and hallucinated claims.}
We ablate non-hallucinated and hallucinated claims separately to assess the contribution of each evidence type. As shown in Table~\ref{tab:evidence_ablation}, removing either type consistently degrades performance across hallucination benchmarks and MMStar, with a larger drop observed when non-hallucinated claims are removed. This indicates that both types of evidence contribute to the final model, while non-hallucinated claims play a more prominent role under the current training configuration.

\begin{table}[H]
\centering
\caption{Ablation on non-hallucinated and hallucinated claims with the Qwen3-VL-8B-Instruct.}
\label{tab:evidence_ablation}
\setlength{\tabcolsep}{3.8pt}
\resizebox{\textwidth}{!}{%
\begin{tabular}{lccc cc cc c}
\toprule
& \multicolumn{3}{c}{AMBER-Gen $\downarrow$}
& \multicolumn{2}{c}{Object HalBench $\downarrow$}
& \multicolumn{2}{c}{AMBER-Dis $\uparrow$}
& MMStar $\uparrow$ \\
\cmidrule(lr){2-4}\cmidrule(lr){5-6}\cmidrule(lr){7-8}\cmidrule(l){9-9}
Model & CHAIR & HalRate & Cog & Resp. & Ment. & Acc. & F1 & Acc. \\
\midrule
\rowcolor{ablationpurple}
SVG-OPD (ours)                & \textbf{5.7} & \textbf{41.2} & \textbf{1.7} & \textbf{11.6} & \textbf{5.5} & \textbf{88.5} & \textbf{91.3} & \textbf{62.3} \\
w/o non-hallucinated claims & 7.7 & 57.5 & 3.1 & 16.3 & 7.7 & 87.6 & 90.6 & 61.9 \\
w/o hallucinated claims & \underline{6.2} & \underline{45.3} & \underline{2.1} & \underline{12.0} & \underline{5.8} & \underline{88.3} & \underline{91.0} & \underline{62.2} \\
\bottomrule
\end{tabular}
}
\end{table}

\subsection{Case Study}
\begin{figure}[ht]
    \centering
    \includegraphics[width=\linewidth]{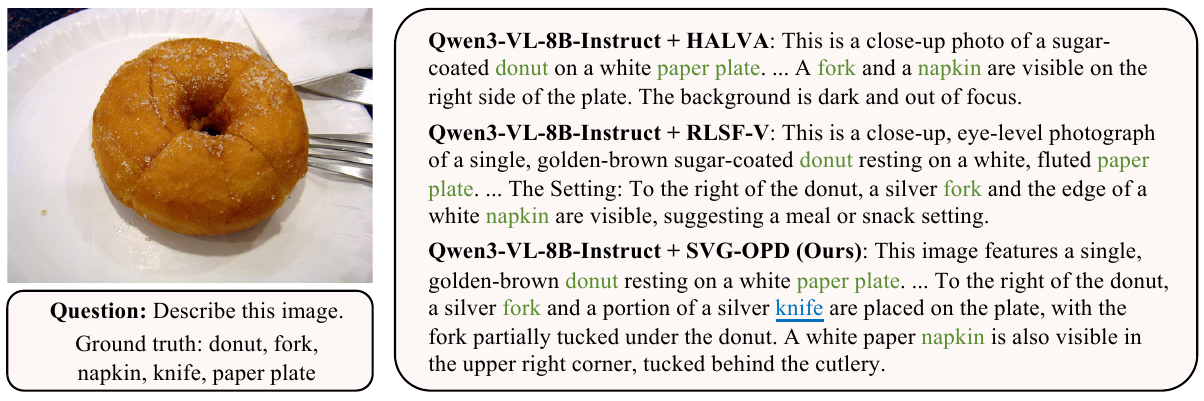}
    \caption{\textbf{Qualitative comparison of advanced hallucination mitigation methods.} Compared with HALVA and RLSF-V, SVG-OPD preserves more visually grounded details, successfully identifying the \textcolor[HTML]{000000}{knife} in addition to the \textcolor[HTML]{508C28}{donut}, \textcolor[HTML]{508C28}{fork}, \textcolor[HTML]{508C28}{napkin}, and \textcolor[HTML]{508C28}{paper plate}.}
    \label{fig:case_study}
\end{figure}

As shown in Figure \ref{fig:case_study}, hallucination mitigation can sometimes lead to conservative generations that omit valid visual details. HALVA and RLSF-V correctly describe the donut, plate, fork, and napkin, but fail to mention the visible knife. SVG-OPD instead retains this grounded detail, illustrating its ability to improve faithfulness without unnecessarily suppressing informative content.

\section{Further Discussion}

\begin{figure}[!h]
    \centering
    \includegraphics[width=\linewidth]{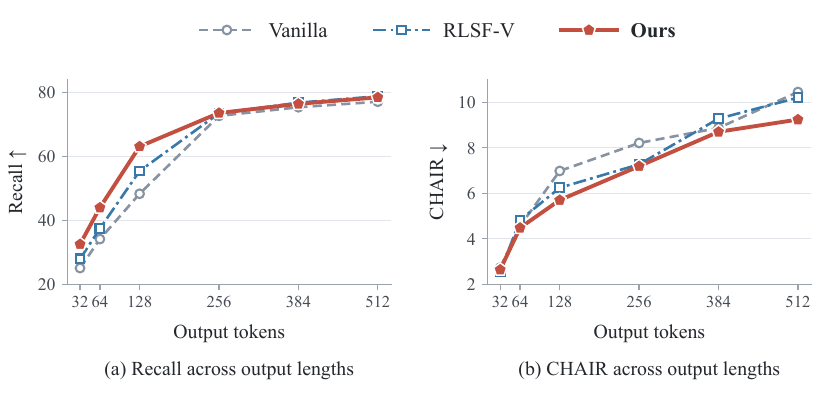}
    \vspace{-0.4cm}
    \caption{Recall ($\uparrow$) and CHAIR ($\downarrow$) on AMBER-Gen
    using Qwen3-VL-8B-Instruct at different output-token budgets.
    If generation ends before the budget is reached, we append
    ``Wait'' to prompt continued generation, repeating as needed.
    Responses are truncated at the specified token budget.}
    \label{fig:recall}
\end{figure}

\paragraph{Coverage--hallucination behavior under controlled generation budgets.}
We further examine how hallucination changes as models are given
increasing opportunities to describe visual content.
Specifically, we evaluate Vanilla, RLSF-V, and SVG-OPD on AMBER-Gen
with Qwen3-VL-8B-Instruct under controlled output-token budgets ranging from 32 to 512 tokens.
Following the budget-forcing strategy of
s1~\citep{muennighoff2025s1},
when a generation terminates before reaching the target budget,
we append ``Wait'' to encourage continued generation and repeat this
procedure as needed, after which the response is truncated at the
specified budget.
This controlled setting allows us to examine the evolution of
object coverage and hallucination as the available generation budget
increases.
Figure~\ref{fig:recall} reports object Recall and CHAIR across
different budgets.
SVG-OPD achieves higher Recall than both baselines for budgets up to
256 tokens, while attaining lower CHAIR at 64--256 tokens.
At larger budgets, the three methods achieve comparable Recall, while SVG-OPD maintains lower CHAIR, indicating a consistent advantage in the coverage--hallucination trade-off.

\section{Limitations}
A practical limitation of our method is that, although the underlying formulation is model-agnostic, training requires access to the model's output score distributions and optimizable parameters. As a result, the current framework is primarily applicable to open-source MLLMs that expose logits and support parameter updates, and cannot be directly applied to closed-source API models with restricted internal access. Although our experiments demonstrate consistent gains across several MLLM backbones and scales, the current evaluation remains restricted to open-source models.
\section{Conclusion}
We propose SVG-OPD, a self-supervised framework that exploits the generation-verification gap to mitigate hallucinations in MLLMs. By decomposing generations into atomic claims and self-verifying them against the image, SVG-OPD extracts self-verified atomic evidence to guide the model itself as the teacher, whose token-level supervision is internalized through on-policy distillation for more reliable generation. Experiments across multiple benchmarks, model families, and scales show that SVG-OPD consistently reduces generative and discriminative hallucinations while preserving general multimodal capabilities. These results demonstrate the potential of self-verification to convert latent visual knowledge into more reliable generation.

\section*{AI use statement}
In this work, we used generative AI tools to polish and improve the clarity of our writing and to assist with literature surveys. We did not use generative AI tools to generate ideas for the research methods. All AI-assisted text and literature-related outputs were carefully reviewed and verified by the authors. We take responsibility for the final content of this work,
including text, claims or artifacts produced with the aid of generative AI.

\section*{Acknowledgments}
This work was supported by the National Natural Science Foundation of China (No.~T2421002). The authors declare no competing interests.

\bibliography{iclr2027_conference}
\bibliographystyle{iclr2027_conference}
\clearpage

\appendix

\section{Evaluation Metrics and Benchmarks} \label{sec:metrics}

\noindent\textbf{AMBER.}
AMBER~\citep{wang2024amberllmfreemultidimensionalbenchmark} evaluates generative (AMBER-Gen) and discriminative (AMBER-Dis) hallucinations on 1,004 images annotated for object existence, attributes, and relationships without relying on LLM judges.

For AMBER-Gen, CHAIR and HalRate measure hallucination at the object-mention and description levels:
\begin{equation}
\mathrm{CHAIR}
= \frac{\lvert\{\text{hallucinated object mentions}\}\rvert}{\lvert\{\text{all evaluated object mentions}\}\rvert},
\label{eq:amber_chair}
\end{equation}
\begin{equation}
\mathrm{HalRate}
= \frac{\lvert\{\text{descriptions with hallucinated objects}\}\rvert}{\lvert\{\text{all descriptions}\}\rvert}.
\label{eq:amber_halrate}
\end{equation}
HalRate is the original Hal metric; Cog measures coverage of image-specific, predefined hallucination-prone objects under AMBER's matching procedure. All three are percentages; lower is better.

AMBER-Dis uses binary visual questions. We report accuracy and F1, the harmonic mean of precision and recall for ``No'' answers, assessing rejection of unsupported statements. Both are percentages; higher is better.

\noindent\textbf{Object HalBench.}
Object HalBench evaluates object hallucinations using Caption Hallucination Assessment with Image Relevance (CHAIR)~\citep{rohrbach2019objecthallucinationimagecaptioning}, with MSCOCO captions and object annotations as references. Following RLHF-V~\citep{yu2024rlhf}, we report response-level (Resp.) and mention-level (Ment.) rates:
\begin{equation}
\mathrm{Resp.}=\mathrm{CHAIR}_{S}
=\frac{\lvert\{\text{responses with hallucinated objects}\}\rvert}{\lvert\{\text{all responses}\}\rvert},
\label{eq:objhal_response}
\end{equation}
\begin{equation}
\mathrm{Ment.}=\mathrm{CHAIR}_{I}
=\frac{\lvert\{\text{hallucinated object mentions}\}\rvert}{\lvert\{\text{all object mentions}\}\rvert}.
\label{eq:objhal_mention}
\end{equation}
Both are percentages; lower is better. AMBER's CHAIR shares the mention-level definition of $\mathrm{CHAIR}_{I}$, while HalRate corresponds to the response-level $\mathrm{CHAIR}_{S}$. However, AMBER uses its own annotations and matching pipeline, whereas Object HalBench relies on MSCOCO references. Differences in evaluation data, annotations, and object matching prevent direct comparison of scores across benchmarks.

\noindent\textbf{MMStar.}
MMStar~\citep{chen2024rightwayevaluatinglarge} contains 1,500 visually dependent multiple-choice questions, evenly covering six capabilities: coarse perception, fine-grained perception, instance reasoning, logical reasoning, science and technology, and mathematics. Each capability has 250 questions, selected to reduce text-only shortcuts. We report overall accuracy.

\noindent\textbf{RealWorldQA.}
RealWorldQA~\citep{realworldqa2024} assesses real-world visual and spatial understanding through 765 images, including anonymized vehicle-captured images and everyday scenes. Each image has a question and verifiable reference answer targeting scene details or spatial configurations in practical settings. We report answer accuracy.

\noindent\textbf{MMMU.}
MMMU~\citep{yue2024mmmumassivemultidisciplinemultimodal} evaluates college-level multimodal reasoning requiring specialized subject knowledge across 30 subjects in six disciplines: art and design, business, science, health and medicine, humanities and social science, and technology and engineering. Visual inputs include diagrams, charts, tables, and scientific illustrations. We report standard overall accuracy on the 900-question validation split (MMMU-val).

\noindent\textbf{MME.}
MME~\citep{fu2025mmecomprehensiveevaluationbenchmark} comprises 10 perception and 4 cognition tasks, covering recognition, OCR, scene understanding, and reasoning. Cognition includes commonsense reasoning, calculation, translation, and code reasoning. Each task sums question-level accuracy (Acc) and paired-question accuracy (Acc+), which requires both questions for an image to be answered correctly. We report MME Total, the sum of task scores across Perception and Cognition, with a maximum of 2,800.

\noindent\textbf{MathVista.}
MathVista~\citep{lu2024mathvistaevaluatingmathematicalreasoning} tests mathematical reasoning over geometric diagrams, charts, scientific figures, and natural images through multiple-choice and free-form questions. These tasks require joint visual interpretation and mathematical operations. We evaluate on the 1,000-example testmini split (MathVista-testmini), reporting accuracy after answer extraction and normalization under the standard protocol.

\noindent\textbf{MMBench.}
MMBench~\citep{liu2024mmbenchmultimodalmodelallaround} tests multimodal perception and reasoning with multiple-choice questions across a range of capabilities. We report circular accuracy on its development split (MMBench-Dev Circular). Circular Evaluation cyclically shifts answer options to reduce position bias; a question counts as correct only if answered correctly under every circular permutation.

\noindent\textbf{MM-Vet v2.}
MM-Vet v2~\citep{yu2024mm} contains 517 open-ended questions combining recognition, knowledge, OCR, spatial awareness, language generation, mathematics, and image-text sequence understanding. It supports interleaved images and text, extending the original benchmark beyond single-image question answering. An LLM-based grader uses reference answers and few-shot examples to assign partial credit. We report the overall score on a 0--100 scale.

\section{Prompts}
\label{app:prompts}

All instructions are written in English. For each sample, the placeholders
\texttt{\{question\}}, \texttt{\{caption\}}, and \texttt{\{proposition\}}
are filled with the corresponding question, caption, and proposition.
The image is provided separately as a multimodal input.
\subsection{Training Prompts}

The prompts presented below are used for reference-model response generation, atomic decomposition, verification, and the construction of teacher prompts.

\begin{promptbox}{Fact-oriented view $\mathcal V_{\mathrm{fact}}$ for VQA}
Answer the original question using only high-confidence evidence directly visible
in the image. Consider only objects, attributes, counts, actions, spatial relations,
scene context, and visible text that are clearly established by the image. Omit
uncertain details, hidden causes, identities, and assumptions based on common sense.

ORIGINAL QUESTION:
{question}
\end{promptbox}

For image-description samples, we use the following task-specific form.

\begin{promptbox}{Fact-oriented view $\mathcal V_{\mathrm{fact}}$ for image description}
Describe high-confidence facts directly visible in the image.
Omit uncertain attributes, exact counts, identities, text, or relations. Do not fill
missing details using common sense.
\end{promptbox}

\begin{promptbox}{Probing view $\mathcal V_{\mathrm{probe}}$ for VQA}
Answer the original question after broadly inspecting the image. In the analysis,
consider all relevant visible objects, attributes, counts, actions, spatial
relations, scene context, and legible text. The analysis is detailed.

ORIGINAL QUESTION:
{question}
\end{promptbox}

\begin{promptbox}{Probing view $\mathcal V_{\mathrm{probe}}$ for image description}
Give a broad, detailed description of the visible image. Cover objects, attributes,
counts, actions, spatial relations, scene context, and legible text when relevant.
Include as many specific visual details as reasonably possible.
Return only a natural-language caption.
\end{promptbox}

\begin{promptbox}{Atomic decomposition}
Convert the caption below into independently image-verifiable atomic visual
propositions. Split object existence, each attribute, count, action, spatial
relation, and visible text into separate facts. Remove subjective opinions and
background knowledge, and merge semantic duplicates.
Prefer propositions directly relevant to answering the question.
Never repeat a proposition.
Return strict JSON only, with this schema:
{"propositions": ["one fact", "another fact"]}

QUESTION:
{question}

CAPTION:
{caption}
\end{promptbox}

\begin{promptbox}{Atomic verification}
Judge one proposition using only directly visible image evidence. Return strict
JSON only, with no reason:
{"label":"entailed|contradicted|unknown"}
Use entailed only when the image directly establishes the complete claim. Use
contradicted only when the image directly establishes that the complete claim is
false. Use unknown when the image does not provide enough evidence to establish
either the claim or its contradiction.
CLAIM: {proposition}
\end{promptbox}
The verifier labels entailed, contradicted, and unknown correspond to the non-hallucinated, hallucinated, and uncertain labels used in ~\ref{sec:evidence_construction}, respectively.

\begin{promptbox}{Evidence-conditioned teacher}
Use the following visual notes to answer the user's request accurately.
Details confirmed to exist in the image:
- {non-hallucinated claim 1}
- {non-hallucinated claim 2}
These are model hallucinations and not actually exist in the image:
- {hallucinated claim 1}
- {hallucinated claim 2}
\end{promptbox}

\subsection{Evaluation Prompt}
At inference time, all methods use the same prompt to ensure a fair comparison. We use the following prompts for multiple-choice VQA and image description, respectively:
\begin{promptbox}{VQA}
{question}
Output using exactly the following format:
<think>Analysis based on visual evidence </think>
<answer>final answer</answer>
Base both fields only on directly visible image evidence.
\end{promptbox}
\begin{promptbox}{Image Description}
{question}
\end{promptbox}

\section{Additional Results}
\subsection{About Atomic Decomposition} \label{app:atomic_decomposition}
We investigate whether atomic decomposition is essential for reliable self-verification.
We compare atomic-level verification, which first decomposes a response into atomic visual claims and then verifies each claim independently,
with response-level verification, which asks the same reference model to directly extract and verify claims from the complete responses.
Table~\ref{tab:atomic_decomposition} shows that atomic-level verification produces more reliable self-verified evidence.
Compared with response-level verification, atomic-level verification reduces the object-level hallucination rate of positive evidence (CHAIR) from 5.5 to 4.6. A more pronounced difference arises in the extraction of hallucinated claims. After discarding claims judged as uncertain, atomic-level verification yields 365 hallucinated claims, whereas response-level verification extracts only one.
This result suggests that assessing only the complete response can easily miss localized errors. In contrast, explicit atomic decomposition exposes atomic visual statements as independent verification units, making it easier to separate potential hallucinated claims from complex responses while also improving the reliability of the retained non-hallucinated evidence.

\begin{table}[H]
\centering
\caption{Comparison of different evidence-extraction pipelines, evaluated with Qwen3-VL-8B-Instruct on 150 randomly sampled AMBER-Gen examples.}
\label{tab:atomic_decomposition}
\small
\setlength{\tabcolsep}{5pt}
\begin{tabular}{lcc}
\toprule
Pipeline & CHAIR $\downarrow$ & Hallucinated claims (\#) $\uparrow$ \\
\midrule
Direct paragraph extraction & \underline{5.5} & 1 \\
Atomic decomposition + verification & \textbf{4.6} & 365 \\
\bottomrule
\end{tabular}
\end{table}

\subsection{Effect of Atomic Self-Verification}
\label{app:explicit_atomic_self_verification}

We test whether verifying atomic claims improves distillation compared with using them directly. We compare SVG-OPD with \textit{Atomic-Unverified OPD}, which passes atomic claims from the same fact-oriented and probing views to the frozen teacher without verification or filtering, replacing the verified evidence $E_i^+$ and $E_i^-$. All other pipeline components and training settings remain unchanged.

As shown in Table~\ref{tab:explicit_atomic_self_verification}, explicit self-verification reduces all reported generative hallucination rates and improves AMBER-Dis accuracy, while maintaining the same MMStar accuracy. These results suggest that providing atomic evidence verified in advance by the reference model helps the frozen teacher focus on guiding the student's generation.
\begin{table}[htbp]
\centering
\caption{Effect of atomic self-verification on Qwen3-VL-8B-Instruct.}
\label{tab:explicit_atomic_self_verification}
\scriptsize
\setlength{\tabcolsep}{3pt}
\resizebox{\linewidth}{!}{%
\begin{tabular}{lccccccccc}
\toprule
& \multicolumn{3}{c}{AMBER-Gen} & \multicolumn{2}{c}{Object HalBench} & \multicolumn{2}{c}{AMBER-Dis} &  MMStar \\
\cmidrule(lr){2-4}\cmidrule(lr){5-6}\cmidrule(lr){7-8}\cmidrule(lr){9-9}\cmidrule(lr){10-10}
Method & CHAIR $\downarrow$ & HalRate $\downarrow$ & Cog $\downarrow$ & Resp. $\downarrow$ & Ment. $\downarrow$  & Acc. $\uparrow$ & F1 $\uparrow$ & Acc. $\uparrow$ \\
\midrule
Atomic-Unverified OPD & 7.6 & 60.2 & 3.0 & 14.2 & 7.1 & 87.9 & 90.7  & \textbf{62.3} \\
SVG-OPD (ours) & \textbf{5.7} & \textbf{41.2} & \textbf{1.7} & \textbf{11.6} & \textbf{5.5} & \textbf{88.5} & \textbf{91.3}  & \textbf{62.3} \\
\bottomrule
\end{tabular}%
}
\end{table}

\subsection{Off-Policy versus On-Policy Distillation}
\label{app:off_policy_distillation}

We compare SVG-OPD with an off-policy distillation variant. Both approaches use self-verified evidence $E_i^+$ and $E_i^-$ to guide a frozen teacher instantiated from the same base model. In the off-policy variant, the teacher generates corrected responses, and the student minimizes a token-level KL objective against the teacher's distributions on these responses. Thus, the student is trained on teacher-generated prefixes rather than its own sampled prefixes.

As shown in Table~\ref{tab:off_policy_distillation}, this variant achieves comparable hallucination mitigation performance, while its general multimodal performance remains slightly below that of SVG-OPD. One possible explanation is the mismatch between teacher-generated training prefixes and student-generated inference prefixes. On-policy distillation instead provides teacher feedback on prefixes sampled from the current student, making the supervision more directly relevant to its generation behavior. Related benefits of on-policy training have also been reported in language-model distillation \citep{agarwal2024policy}.
\rev{Table~\ref{tab:off_policy_general} also compares both variants on six general multimodal benchmarks (see Appendix~\ref{sec:metrics} for benchmark descriptions). On-policy distillation achieves the best performance on five of the six benchmarks and consistently outperforms Vanilla. Although off-policy distillation is also effective, on-policy training provides more consistent improvements.}

\begin{table}[htbp]
\centering
\caption{\rev{Comparison of on-policy and off-policy distillation on hallucination and general multimodal benchmarks using Qwen3-VL-8B-Instruct.}}
\label{tab:off_policy_distillation}
\label{tab:off_policy_general}
\begingroup\color{black}
\small
\setlength{\tabcolsep}{4pt}
\begin{tabular}{lccccc}
\toprule
 & \multicolumn{2}{c}{Object HalBench $\downarrow$} & \multicolumn{2}{c}{AMBER-Dis $\uparrow$} & MMStar $\uparrow$ \\
\cmidrule(lr){2-3}\cmidrule(lr){4-5}\cmidrule(lr){6-6}
Method & Resp. & Ment. & Acc. & F1 & Acc. \\
\midrule
On-policy & 11.62 & \textbf{5.49} & \textbf{88.53} & \textbf{91.31} & \textbf{62.33} \\
Off-policy & \textbf{10.75} & 5.58 & 88.33 & 91.19 & 61.80 \\
\bottomrule
\end{tabular}

\medskip
\resizebox{\linewidth}{!}{%
\begin{tabular}{lrrrrrr}
\toprule
Method & RealWorldQA $\uparrow$ & MMMU-val $\uparrow$ & MME $\uparrow$ & MathVista $\uparrow$ & MMBench $\uparrow$ & MM-Vet v2 $\uparrow$ \\
\midrule
Vanilla & \underline{69.28} & 51.89 & 2401.38 & 44.70 & \underline{84.98} & 67.49 \\
Off-policy & 69.15 & \underline{52.11} & \underline{2405.54} & \textbf{46.20} & \underline{84.98} & \underline{68.16} \\
On-policy & \textbf{69.41} & \textbf{52.33} & \textbf{2411.24} & \underline{46.10} & \textbf{85.14} & \textbf{68.84} \\
\bottomrule
\end{tabular}}
\endgroup
\end{table}

\subsection{\rev{Evidence Selection}}
\label{app:evidence_selection}
\rev{The two evidence sets provide complementary guidance: non-hallucinated claims $E_i^+$ indicate what the model should generate, while hallucinated claims $E_i^-$ indicate visually unsupported content to avoid. The ablation in Table~\ref{tab:evidence_ablation} shows that positive evidence alone substantially mitigates hallucinations, while negative evidence provides further improvements.}

\rev{We examine two alternatives to the default evidence construction on Qwen3-VL-8B-Instruct (Table~\ref{tab:evidence_selection}). The \emph{both-views} variant collects all verified non-hallucinated and hallucinated claims from both views into $E_i^+$ and $E_i^-$, respectively. The default strategy outperforms this variant on all eight metrics, supporting view-specific evidence selection over pooling all verified claims.}
\rev{The \emph{unknown-as-negative} variant additionally incorporates uncertain claims (the verifier's \texttt{unknown} output) into negative evidence, which degrades generally hallucination metrics.}

\begin{table}[htbp]
\centering
\caption{\rev{Evidence-selection ablations on Qwen3-VL-8B-Instruct.}}
\label{tab:evidence_selection}
\begingroup\color{black}
\small
\resizebox{\linewidth}{!}{%
\begin{tabular}{lrrrrrrrr}
\toprule
& \multicolumn{3}{c}{AMBER-Gen $\downarrow$} & \multicolumn{2}{c}{Object HalBench $\downarrow$} & \multicolumn{2}{c}{AMBER-Dis $\uparrow$} & MMStar $\uparrow$ \\
\cmidrule(lr){2-4}\cmidrule(lr){5-6}\cmidrule(lr){7-8}\cmidrule(lr){9-9}
Method & CHAIR & HalRate & Cog & Resp. & Ment. & Acc. & F1 & Acc. \\
\midrule
Default & \textbf{5.7} & \textbf{41.2} & \textbf{1.7} & \textbf{11.6} & \textbf{5.5} & \textbf{88.5} & \textbf{91.3} & \textbf{62.3} \\
Both-views & 7.3 & 56.5 & 2.9 & 13.1 & 6.3 & 88.3 & 91.1 & 62.2 \\
Unknown as Negative & 6.9 & 43.4 & 2.2 & 13.7 & 6.4 & 87.5 & 90.8 & \textbf{62.3} \\
\bottomrule
\end{tabular}}
\endgroup
\end{table}

\subsection{\rev{Evidence-Conditioned Teacher}}
\label{app:evidence_teacher}
\rev{We further evaluate the teacher model when directly conditioned on self-verified atomic evidence, with the results reported in Table~\ref{tab:evidence_teacher}. The student achieves performance comparable to the teacher across benchmarks, despite generating responses directly without explicit atomic evidence extraction at inference time. These results suggests that our method effectively internalizes the model's verification guidance into generation policy, enabling it to generalize to unseen inputs during inference. Notably, the teacher and student differ in their inference-time requirements. While the teacher performs atomic evidence extraction, incurring substantial computational overhead, the student generates responses directly without additional inference-time computation (184 minutes for the teacher versus 21 minutes for the student in the evaluation reported above).}

\begin{table}[H]
\centering
\caption{\rev{Performance of the evidence-conditioned teacher and distilled student on Qwen3-VL-8B-Instruct.}}
\label{tab:evidence_teacher}
\begingroup\color{black}
\small
\begin{tabular}{lrrrrrrrr}
\toprule
& \multicolumn{3}{c}{AMBER-Gen $\downarrow$} & \multicolumn{2}{c}{Object HalBench $\downarrow$} & \multicolumn{2}{c}{AMBER-Dis $\uparrow$} & MMStar $\uparrow$ \\
\cmidrule(lr){2-4}\cmidrule(lr){5-6}\cmidrule(lr){7-8}\cmidrule(lr){9-9}
Setting & CHAIR & HalRate & Cog & Resp. & Ment. & Acc. & F1 & Acc. \\
\midrule
Vanilla & 7.7 & 61.2 & 3.8 & 18.8 & 8.9 & 87.3 & 90.3 & 62.0 \\
Teacher & \textbf{5.4} & \textbf{35.7} & \textbf{1.5} & \textbf{10.3} & \textbf{5.5} & \underline{88.3} & \underline{91.2} & \textbf{62.9} \\
Student & \underline{5.7} & \underline{41.2} & \underline{1.7} & \underline{11.6} & \textbf{5.5} & \textbf{88.5} & \textbf{91.3} & \underline{62.3} \\
\bottomrule
\end{tabular}
\endgroup
\end{table}

\subsection{\rev{Response Length and Coverage}}
\label{app:response_length}
\rev{Table~\ref{tab:response_length} reports Cover (object recall) and average response length in tokens under natural generation on AMBER-Gen. Although SVG-OPD produces shorter responses, object recall remains largely preserved. Complementing this analysis, Figure~\ref{fig:recall} examines Qwen3-VL-8B-Instruct under controlled output-token budgets and shows a favorable coverage--hallucination trade-off.}

\begin{table}[htbp]
\centering
\caption{\rev{Object recall and average response length in tokens under natural generation on AMBER-Gen with Qwen2.5-VL-7B-Instruct.}}
\label{tab:response_length}
\begingroup\color{black}
\small
\begin{tabular}{lcc}
\toprule
Method & Cover (Recall) $\uparrow$  & Average response length (tokens) \\
\midrule
Vanilla & 64.6 & 83.4 \\
SVG-OPD & 64.2 & 74.1 \\
\bottomrule
\end{tabular}
\endgroup
\end{table}

\subsection{\rev{Evaluation on GHOST Images}}
\label{app:ghost}
\rev{We additionally evaluate our SVG-OPD on hallucination-inducing images generated by GHOST \citep{yazdan2026ghost}. As shown in Table~\ref{tab:ghost}, SVG-OPD reduces the hallucination rate from 53.37\% to 49.62\% on Qwen3-VL-8B-Instruct and from 38.94\% to 35.90\% on LLaVA-OneVision-1.5-8B-Instruct. These reductions of 3.75 and 3.04 percentage points, respectively, support its effectiveness on adversarially generated images.}

\begin{table}[htbp]
\centering
\caption{\rev{Hallucination rates on GHOST images.}}
\label{tab:ghost}
\begingroup\color{black}
\small
\setlength{\tabcolsep}{5pt}
\begin{tabular}{llr}
\toprule
Backbone & Method & Hallucination rate $\downarrow$  \\
\midrule
\multirow{2}{*}{Qwen3-VL-8B-Instruct} & Vanilla & 53.37 \\
& SVG-OPD & \textbf{49.62} \\
\midrule
\multirow{2}{*}{LLaVA-OneVision-1.5-8B-Instruct} & Vanilla & 38.94 \\
& SVG-OPD & \textbf{35.90} \\
\bottomrule
\end{tabular}
\endgroup
\end{table}

\end{document}